\pdfoutput=1
\documentclass[letterpaper]{article} 
\usepackage{aaai2027}
\nocopyright 
\usepackage[hyphens]{url}  
\usepackage{graphicx} 
\usepackage{natbib}  
\usepackage{caption} 
\usepackage{amsmath}
\usepackage{amssymb}
\usepackage{amsthm}
\usepackage{mathtools}
\usepackage{algorithm}
\usepackage{algorithmic}
\usepackage{xcolor}

\usepackage{newfloat}
\usepackage{listings}
\DeclareCaptionStyle{ruled}{labelfont=normalfont,labelsep=colon,strut=off} 
\floatstyle{ruled}
\newfloat{listing}{tb}{lst}{}
\floatname{listing}{Listing}

\usepackage{booktabs}
\usepackage{multirow}

\newtheorem{assumption}{Assumption}

\newtheorem{theorem}{Theorem}

\title{Agentic Skill Attribution via Causal Graph Discovery}
\author{
    Yuzhu Mao\textsuperscript{\rm 1},
    Liang Zhao\textsuperscript{\rm 1,\rm 2}\corresponding
}
\affiliations{
    \textsuperscript{\rm 1}Emory University\\
    \textsuperscript{\rm 2}Causal Dynamics Lab\\
    yuzhu.mao@emory.edu, liang.zhao@emory.edu
}

\begin{document}

\maketitle

\begin{abstract}
    As large language model (LLM) agents are deployed in increasingly complex interactive environments, reusable skill documents have emerged as a modular way to store procedural knowledge. These documents can be incorporated into the agent's input context as needed. However, recent benchmarks reveal that even carefully crafted skill documents can contain redundant or harmful chunks that degrade task performance. This motivates the problem of \textit{agentic skill attribution}, which asks how individual skill chunks influence task success. To address this problem, this paper proposes Skill Attribution via Causal Discovery (SACD), a framework that recovers the skill--behavior--outcome attribution pathway by modeling agent-environment interactions as a heterogeneous graph over task contexts, skill chunks, agent behaviors, and task success. SACD collects both skill-level and behavior-level interventional data to mitigate confounding in observational rollouts, and adapts differentiable causal discovery to jointly learn the underlying causal structure and mechanisms. The learned model supports two attribution settings: \textit{post-hoc diagnosis}, which identifies beneficial, harmful, or neutral chunks based on the behaviors promoted within executed trajectories, and \textit{pre-hoc prediction}, which estimates skill-induced behavior and outcome distributions prior to execution. Across multiple benchmarks, SACD's post-hoc diagnosis enables harmful-chunk removal that improves success rates by 20.3$\%$ on average, and neutral-chunk pruning that compresses skill text by 31.5$\%$ with negligible performance loss. In pre-hoc settings, SACD also consistently outperforms correlation-based and standard causal discovery baselines in behavior and outcome prediction. These results highlight SACD's potential for interpreting, auditing, and improving agent skill documents.
    \end{abstract}

    \section{Introduction}

    Prompting has long been a central mechanism for adapting large language models (LLMs) to downstream tasks~\cite{zhou2023ape,pryzant2023protegi,yang2024opro}. However, as LLM agents are deployed in increasingly complex interactive environments, relying on a single prompt to encode all relevant instructions, examples, and tool-use conventions becomes increasingly fragile. Long prompts are costly and difficult to maintain, and models may fail to reliably attend to critical information when the context is long~\cite{liu2024lost}. This has motivated recent agent systems to externalize reusable procedural knowledge into modular skills that can be incorporated into the agent context for new tasks. A skill document typically contains multiple semantic chunks, such as natural-language workflows, tool-use guidelines, and executable code snippets. Recent work has shown that such skills can be accumulated from experience and reused to improve agent performance~\cite{wang2023voyager,zhao2024expel,wang2024awm}, and large-scale skill retrieval has become an emerging component of agent systems~\cite{cho2026skillret,zheng2026skillrouter}.

    Nevertheless, different chunks of a retrieved skill document may still have different impacts on a downstream task. Some chunks can encourage useful subgoals or prevent common mistakes, while others may be redundant for the current task or even misleading when transferred across environments. Recent benchmarks further suggest that skill documents, even when specifically crafted for the downstream task by humans or LLMs, may hurt agent performance in realistic settings~\cite{liu2026skillwild,li2026skillsbench}. Consequently, evaluating the effect of a skill document requires fine-grained attribution at the chunk level, rather than relying on whole-document relevance alone.

    Although the need for skill attribution is increasingly recognized, agentic skill attribution remains largely underexplored. Substantial work in traditional NLP attribution can trace model outputs back to input skills using internal signals such as attention and gradients~\cite{wiegreffe2019attention,abnar2020quantifying,simonyan2014saliency,sundararajan2017ig}, or perturbation techniques~\cite{cohenwang2024contextcite,horovicz2024tokenshap,xiao2025tokenshapley}. However, these settings differ fundamentally from LLM-agent workflows, where a skill chunk can trigger a multi-step trajectory involving planning, tool calls, and non-differentiable state transitions. Agentic skill attribution therefore cannot rely solely on internal neural signals, nor can it bypass the intermediate behaviors that bridge skills and outcomes. Recent attribution methods designed for LLM agents, such as failure attribution~\cite{zhang2025whowhen,zhang2025agentracer,wang2026chief,wang2026agenttrace,car2026}, partially address the need to reason over trajectories by localizing decisive steps within a rollout. However, they operate within the behavior space without tracing back to the underlying skill chunks that induce these behaviors. This leaves the open problem of \textit{agentic skill attribution}, which asks how specific skill chunks shape task outcomes through intermediate behaviors.

    To address this problem, this paper introduces Skill Attribution via Causal Discovery (SACD), a framework for recovering the full skill--behavior--outcome attribution pathway. First, to mitigate confounding factors such as task difficulty and inter-chunk correlations, SACD collects interventional rollouts at two levels by perturbing skill chunks to trace behavioral shifts and by perturbing behavior patterns to measure downstream changes in task success. However, given the combinatorial explosion of both skill chunks and behavior spaces, exhaustive interventions are practically infeasible. This motivates SACD to leverage causal discovery, rather than fitting surface correlations, to generalize beyond incomplete interventions. Specifically, it represents agent interaction as a heterogeneous causal graph over task context, skill chunks, intermediate behaviors, and task outcomes. This representation allows nodes to carry high-dimensional semantic features and enables causal estimation among heterogeneous variables. Furthermore, as classical causal discovery pipelines that decouple graph structure learning from mechanism estimation tend to be fragile in this high-dimensional and limited-intervention setting, SACD adapts differentiable causal discovery~\cite{brouillard2020dcdi} to jointly optimize the causal graph and its underlying mechanisms to solve the agentic skill attribution problem.

    Extensive experiments across multiple diverse agent benchmarks, including ALFWorld~\cite{shridhar2021alfworld}, BabyAI~\cite{chevalier2019babyai}, $\tau$-bench~\cite{yao2024taubench}, and AppWorld~\cite{trivedi2024appworld}, demonstrate the effectiveness of SACD across two attribution settings, post-hoc diagnosis after execution and pre-hoc prediction before execution. For post-hoc diagnosis, SACD achieves the highest precision in identifying harmful chunks, and removing these diagnosed harmful chunks yields a 20.3$\%$ average increase in success rate. Additionally, removing chunks diagnosed as neutral by SACD yields an effective trade-off, reducing token consumption by 31.5$\%$ on average with only a negligible impact on performance. For pre-hoc prediction, where execution trajectories are unavailable for the target task, SACD more accurately estimates skill-induced behavior and outcome distributions and demonstrates strong generalization over baselines.

    In summary, the contributions of this paper are threefold:
    \begin{itemize}
        \item \textbf{Problem Formulation:} This paper formulates agentic skill attribution as chunk-level, behavior-mediated causal effect estimation under two inference settings, post-hoc diagnosis with an observed trajectory and pre-hoc prediction for unexecuted target tasks.
        \item \textbf{Methodology:} We formulate agent interactions as a heterogeneous skill--behavior--outcome graph, and adapt differentiable causal discovery to jointly learn the causal structure and underlying mechanisms from limited interventional data.
        \item \textbf{Empirical Validation:} Extensive experiments across multiple agent benchmarks show that SACD delivers accurate and interpretable attributions in both inference settings, outperforming existing baselines in harmful-chunk removal, context compression, behavior and outcome prediction, and unseen-task generalization.
\end{itemize}

\section{Related Work}

This section reviews previous work that motivate the proposed skill attribution framework.

\subsection{Prompt Attribution and Optimization}

Prompt attribution aims to identify which parts of the input prompt contribute most to the LLM response. Gradient-based methods propagate sensitivity from the output to input tokens~\cite{simonyan2014saliency,sundararajan2017ig}. Attention-based methods instead read importance from attention weights, or aggregate attention maps across layers to estimate token relevance~\cite{abnar2020quantifying,chefer2021transformer,chefer2021generic}. Recent work debates the faithfulness of these saliency scores as causal effects~\cite{jain2019attention,wiegreffe2019attention}, and proposes perturbation-based methods that estimate effects by ablating or perturbing the input context and observing response changes~\cite{cohenwang2024contextcite, horovicz2024tokenshap, xiao2025tokenshapley, kang2025abo}.

Prompt-side methods also support prompt optimization, compression, and token-level editing~\cite{zhou2023ape,pryzant2023protegi,yang2024opro,jiang2023llmlingua,jiang2024longllmlingua,pan2024llmlingua2,kang2025abo}. Although these methods can decide which context spans matter for the output, they only capture effects on end-task metrics, without modeling the intermediate decision process. They therefore do not directly transfer to interactive agents, where the input context affects the task result indirectly through subsequent behavior patterns.

\subsection{Behavior Attribution in LLM Agents}

In LLM agent behavior analysis, step-level credit assignment provides denser signals for intermediate steps than the sparse outcome reward~\cite{lightman2024verify,wang2024mathshepherd,setlur2024rewarding}. However, localizing the decisive steps in an agent rollout remains challenging. The Who\&When benchmark~\cite{zhang2025whowhen} reveals the shortcomings of current LLMs in identifying the real root cause of failures given complex dependencies among agents and steps. Follow-up works explicitly model such dependencies with graphs and trace root causes from propagated symptoms~\cite{wang2026chief,wang2026agenttrace}.

Another line of work localizes decisive steps through counterfactual analysis, such as fault injection~\cite{zhang2025agentracer}, counterfactual replay~\cite{car2026}, and counterfactual credit assignment~\cite{harutyunyan2019hca,mesnard2021cca,meulemans2023cocoa}. These methods causally measure dependencies among intermediate agent behaviors, but the attribution stays within the behavior layer. Which parts of the input context cause these decisive behaviors remains unexplored.

\begin{figure*}[!t]
    \centering
    \includegraphics[width=\textwidth]{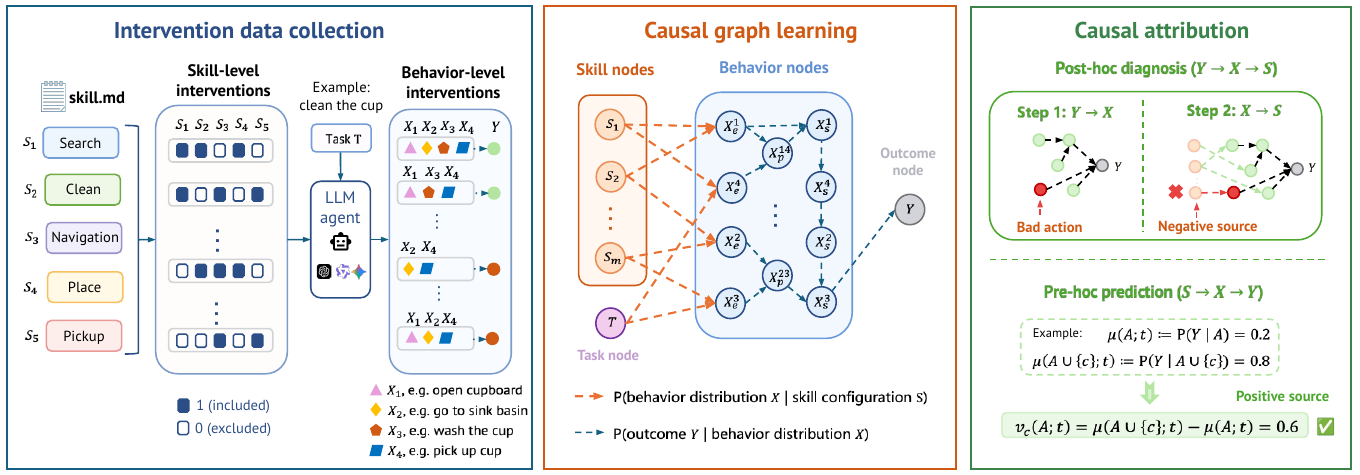}
    \caption{Overview of the proposed skill attribution via causal discovery~(SACD) framework. The learned causal graph illustrates how skill chunks influence task outcomes through behavior mediators. For instance, the path $S' \to X_e^1 \to X_p^{14} \to X_s^4 \to Y$ indicates that chunk $S'$ encourages opening the cupboard to maintain the correct action sequence before picking up the cup, thereby facilitating a successful pickup and ultimately improving the overall task success rate.}
    \label{fig:framework}
\end{figure*}

\section{Problem Formulation}

This section formulates the target problem of skill attribution and clarifies the main challenges addressed in this work.

\paragraph{Input and output.}
Given a retrieved skill document and a target task, the skill attribution problem asks which parts of the skill document have positive, negative, or neutral effects on successful task completion under a given skill configuration. A skill document is partitioned at paragraph boundaries into $m$ semantic chunks. Let $\mathcal{M}:=\{1,\ldots,m\}$ denote the index set of all chunks, whose presence is encoded by the source random vector $\mathcal S=(\mathcal S_1,\dots,\mathcal S_m)\in\{0,1\}^m$. For any subset $A\subseteq\mathcal{M}$, let $s_A\in\{0,1\}^m$ denote the binary configuration assigned to $\mathcal S$, where $(s_A)_j=1$ indicates the presence of chunk $j$ and $(s_A)_j=0$ its removal. For a background configuration $A\subseteq\mathcal M\setminus\{c\}$, an attribution method assigns a real-valued score to each candidate chunk $c\in\mathcal M\setminus A$, indicating the effect of adding $c$ to the current skill configuration.

\paragraph{Attribution target.}
Let $\mu(A;t)$ denote the expected task success when the agent is run on task $t$ with the skill configuration $s_A$. The target utility of chunk $c$ under background $A$ is the contrast
\begin{equation}\label{eq:problem_attr_target}
v_c(A;t)
=
\mu(A\cup\{c\};t)-\mu(A;t).
\end{equation}
Here $\operatorname{sign}(v_c(A;t))$ determines whether adding chunk $c$ is helpful, harmful, or neutral for task $t$, and $|v_c(A;t)|$ measures the magnitude of this effect. A well-calibrated attribution should preserve both properties.

\paragraph{Inference settings.}
Attribution may be conducted in two settings. In the \emph{post-hoc} setting, an agent trajectory has already been observed, and the goal is to diagnose how skill chunks contributed to the realized outcome through their induced behavior patterns. In the \emph{pre-hoc} setting, no trajectory is available for the target task, so the attribution must estimate $v_c(A;t)$ from the task and skill configuration alone.

\paragraph{Key challenges.} This work focuses on three challenges in the skill attribution problem. First, a skill chunk may influence the outcome indirectly through agent behavior, rather than through an immediate skill-to-outcome relation. The effect of a skill should be traced to the agent behaviors it encourages or suppresses. Therefore, \emph{behavior-mediated attribution} is needed to enhance interpretability.

Second, correlation-based models that rely solely on surface associations can misattribute credit to chunks that merely correlate with success, while failing to accurately capture interacting skill effects in frequent co-occurrence scenarios. Thus, \emph{effect estimation beyond correlation}, such as causal estimation, is required for reliable attribution, especially under noisy or biased data.

Third, \emph{pre-hoc attribution} is challenging because no trajectory or outcome is observed for the target task. The method must infer how a skill configuration would shape behavior and success from the semantics of the task and skill chunks alone, while still estimating causal chunk effects rather than mere text relevance.

\section{Method: Skill Attribution via Causal Discovery}

To pursue the above goals, SACD builds the attribution pipeline in three steps. First, to enable behavior-mediated attribution, the agent interaction is represented as a heterogeneous graph consisting of task, skill, behavior, and outcome nodes. The behavior layer is designed to encode behavior existence, pairwise ordering, and execution success, so that dependencies inside a trajectory are modeled rather than collapsed into an unstructured behavior set.

Second, to learn the causal relations in this representation, two levels of interventional data are collected. Skill-level interventions perturb skill-chunk configurations to learn the causal graph and mechanisms from source skill nodes to behavior nodes. Behavior-level interventions perturb behavior patterns to learn the causal graph and mechanisms from behavior nodes to the outcome.

Third, the learned mechanisms are designed to directly estimate the behavior distribution induced by a skill configuration and the resulting task success $\mu(A;t)$. The chunk utility $v_c(A;t)$ is then computed as a contrast between task-success estimates. The learned model therefore has two usage modes. With an observed rollout, it supports post-hoc diagnosis of behavior and chunk effects. Without an observed rollout, it can predict the behavior distribution induced by a skill configuration and propagate it to the success probability.

The following subsections introduce the modules in order: graph construction, intervention data sampling, causal graph learning, and the two attribution modes.

\subsection{Graph Construction with Structural Constraints}\label{subsec:graph}

To formally model the components involved in the agent interaction, SACD constructs a heterogeneous causal graph with the full node set $\mathcal{V} = \{\mathcal{T}\} \cup \{\mathcal{S}_1, \ldots, \mathcal{S}_m\} \cup \{\mathcal{X}_1, \ldots, \mathcal{X}_q\} \cup \{\mathcal{Y}\}$. The task context constitutes a task node $\mathcal{T}$, and the $m$ skill chunks form the skill nodes $\mathcal{S} = (\mathcal{S}_1, \ldots, \mathcal{S}_m)$. To capture behavior-level features comprehensively, the behavior layer is partitioned into three classes, $\mathcal X=\mathcal X_e\cup\mathcal X_p\cup\mathcal X_s$, whose union contains $q$ behavior nodes in total. Here $\mathcal X_e$ contains existence nodes indicating whether a behavior appears in the rollout, $\mathcal X_p$ contains pair-order nodes indicating the relative order of behavior pairs, and $\mathcal X_s$ contains success nodes indicating whether a behavior is successfully executed. Finally, an outcome node $\mathcal{Y}$ denotes the result of the whole rollout.

Each node in $\mathcal{V}$ is associated with a specific feature representation designed to capture all decision-influencing factors for a given agent and environment:
\begin{itemize}
    \item \textbf{Task Node ($\mathcal{T}$):} Represented by the text embedding of the task description, denoted as $\boldsymbol{t}$.
    \item \textbf{Skill Nodes ($\mathcal{S}_j$):} For each chunk $j \in \mathcal{M}$, $\mathcal S_j$ is the binary presence variable, and the text embedding of the corresponding paragraph is denoted as $\boldsymbol e_j$.
    \item \textbf{Behavior Nodes ($\mathcal{X}_e$, $\mathcal{X}_p$, $\mathcal{X}_s$):}
	    Let $\mathcal{N}:=\{1,\ldots,n\}$ denote the index set of primitive behavior types. For each behavior $i \in \mathcal{N}$, its existence node is associated with a scalar feature $x_e^i\in[0,1]$ indicating the probability that behavior $i$ appears across rollouts, and its success node is associated with a scalar feature $x_s^i\in\{0,1\}$. For each pair of behaviors $i, j \in \mathcal{N}, i<j$, their pair-order node is associated with a scalar feature $x_p^{ij}\in\{0,1\}$, where $x_p^{ij}=1$ indicates that $i$ occurs before $j$ in the rollout.\footnote{The three behavior-node types have consistency constraints. In actual deployment, existence nodes first determine the feasible behavior set, and pair-order values are then induced by an order sampled over the existing behaviors.}
    \item \textbf{Outcome Node ($\mathcal{Y}$):} Represented directly by the binary task outcome variable $y \in \{0, 1\}$, where $y=1$ denotes a successful task execution.
\end{itemize}

The core objective is to discover the underlying causal edges within the full node set $\mathcal{V}$. However, standard causal discovery without structural constraints may return graphs that violate the temporal order of agent execution. In skill attribution, the task context $\mathcal{T}$ and the skill nodes $\mathcal{S}$ are fixed before any agent action. Furthermore, the framework is designed to dissect the causal impact of the skill nodes by examining how they reshape the behavior distribution, and how these behavioral shifts translate into task success. Therefore, the graph search space is restricted to a structurally constrained DAG space $\mathcal{G}_{\Omega} = \bigl\{\, G : G \text{ is a DAG}, \, \{\mathcal{X}, \mathcal{Y}\} \not\to \{\mathcal{S}, \mathcal{T}\}, \, \mathcal{S} \not\to \mathcal{Y} \,\bigr\}$.

\subsection{Intervention Data Sampling}

To estimate the skill-to-behavior distribution $P(\mathcal X\mid do(\mathcal S),\mathcal T)$ and the behavior-to-outcome distribution $P(\mathcal Y\mid do(\mathcal X),\mathcal T)$, SACD collects two types of interventional rollout data:
\begin{itemize}
    \item \textbf{Skill-level interventions:} A subset $A\subseteq\mathcal{M}$ is drawn by Monte Carlo sampling, and the agent is executed under the intervention $do(\mathcal S=s_A)$ to collect the induced behavior configuration and final outcome, where the chunks in $A$ keep their original order. The skill-level intervention data is denoted as $\mathcal{D}_{\mathrm{s}}$ with recorded intervention targets $\mathcal{I}_{\mathrm{s}}$.
    \item \textbf{Behavior-level interventions:} Let $\boldsymbol x=(\boldsymbol x_e,\boldsymbol x_p,\boldsymbol x_s)$ denote a complete behavior-feature configuration over $\mathcal X$. Given a collected rollout, a behavior-node intervention target set $B$ is formed by intervening on $\boldsymbol x$ (e.g., forcing, suppressing, or reordering certain behaviors subject to physical feasibility) to define the intervention $do(\mathcal X=\boldsymbol x_B)$, where $\boldsymbol x_B$ denotes the resulting intervened behavior configuration. The behavior-level intervention data is denoted as $\mathcal{D}_{\mathrm{x}}$ with recorded intervention targets $\mathcal{I}_{\mathrm{x}}$.
\end{itemize}

The two levels play different roles: skill-level interventions identify which skill chunks causally lead to certain behavior patterns, while behavior-level interventions identify which behavior patterns causally lead to success. Since the number of skill chunks and behavior nodes can be large, exhaustive intervention over all possible configurations is generally infeasible, and the collected intervention data is typically incomplete.

\subsection{Two-Stage Causal Graph Learning}

In SACD, the target graph should capture the causal relations from skill~/~task nodes to behavior nodes, dependencies among behavior nodes, and causal relations from behavior nodes to the outcome node.

This modeling task faces three practical challenges. First, exhaustive intervention over all skill and behavior configurations is infeasible, so the intervention data is typically incomplete. Second, the graph is heterogeneous with high-dimensional node features, requiring expressive neural architectures to model node-level effects. Third, causal discovery and mechanism learning are closely coupled in this setting, as structural errors in the discovered paths shift the conditional mechanisms used for effect estimation, which ultimately propagates errors through the model.

SACD adopts DCDI~(Differentiable Causal Discovery from Interventional Data) algorithm~\cite{brouillard2020dcdi} as the underlying solver for this objective. The graph-learning objective is to recover a set of causal graphical models~(CGMs) over the node set. Specifically, these CGMs are defined over a graph $G=(\mathcal V,E)$ and specify a joint distribution over $D$ node features $\mathbf v=(\mathbf v_1,\ldots,\mathbf v_D)$ through the factorization $p(\mathbf v)=\prod_{j=1}^{D}p_j(\mathbf v_j\mid \mathbf v_{\pi_j^G})$, where $\pi_j^G$ denotes the parents of node $j$. For each intervention regime $k$, the intervention target set $I_k\subseteq\mathcal V$ specifies which node mechanisms are replaced by intervention-specific mechanisms, while non-target mechanisms remain shared across regimes.

Let $\mathcal D=\{\mathcal D^{(k)}\}_{k=0}^{K}$ denote the collected intervention data, with intervention targets encoded by $\mathcal I=\{I_0,\ldots,I_K\}$. DCDI learns $G$ and neural mechanism parameters $\theta$ by maximizing the aggregate log-likelihood across intervention regimes:
\begin{equation}\label{eq:dcdi_profile_likelihood}
\mathcal L(G,\mathcal I;\mathcal D)
:=
\sup_{\theta}
\sum_{k=0}^{K}
\sum_{\mathbf v\in\mathcal D^{(k)}}
\log f^{(k)}(\mathbf v;G,\mathcal I,\theta).
\end{equation}
where $f^{(k)}(\mathbf v;G,\mathcal I,\theta)$ denotes the likelihood assigned to sample $\mathbf v$ by the regime-$k$ node-feature distribution modeled under graph $G$, targets $\mathcal I$, and mechanism parameters $\theta$. By maximizing Eq.~\eqref{eq:dcdi_profile_likelihood} under an explicit DAG constraint, non-target mechanisms are encouraged to remain invariant across intervention regimes as the graph evolves. In this way, causal structure and causal mechanisms are learned jointly rather than in two separate steps.

SACD learns the full graph by solving two subproblems, one using the skill-level intervention family $(\mathcal D_{\mathrm{s}},\mathcal I_{\mathrm{s}})$ and the other using the behavior-level intervention family $(\mathcal D_{\mathrm{x}},\mathcal I_{\mathrm{x}})$. The skill-stage subproblem is defined over $\{\mathcal T\}\cup\mathcal S\cup\mathcal X$, while the behavior-stage subproblem is defined over $\{\mathcal T\}\cup\mathcal X\cup\{\mathcal Y\}$. Let $\mathcal G_{\Omega}^{\mathrm{s}}$ and $\mathcal G_{\Omega}^{\mathrm{x}}$ denote the corresponding restrictions of $\mathcal G_{\Omega}$ to these two node sets. The skill-stage graph $G_{\mathrm{s}}$ is learned from $\mathcal D_{\mathrm{s}}$ and $\mathcal I_{\mathrm{s}}$, capturing the causal mechanisms from $(\mathcal S,\mathcal T)$ to $\mathcal X$:
\begin{equation}\label{eq:skill_dcdi_objective}
\widehat G_{\mathrm{s}}
\in
\operatorname*{arg\,max}_{G\in\mathcal G_{\Omega}^{\mathrm{s}}}
\Bigl\{
\mathcal L(G,\mathcal I_{\mathrm{s}};\mathcal D_{\mathrm{s}})
-\lambda_G\|M^G\|_0
\Bigr\}.
\end{equation}
This stage estimates the behavior distribution induced by skill interventions, corresponding to $P(\mathcal X\mid do(\mathcal S),\mathcal T)$. In actual optimization, a candidate graph is represented by a binary adjacency mask $M^G$, where $M^G_{ij}=1$ indicates an edge $i\to j$. The $\ell_0$ penalty on $M^G$ explicitly controls graph sparsity.

Similarly, the behavior-stage graph $G_{\mathrm{x}}$ is learned from $\mathcal D_{\mathrm{x}}$ and $\mathcal I_{\mathrm{x}}$, capturing causal mechanisms from $(\mathcal X,\mathcal T)$ to $\mathcal Y$:
\begin{equation}\label{eq:behavior_dcdi_objective}
\widehat G_{\mathrm{x}}
\in
\operatorname*{arg\,max}_{G\in\mathcal G_{\Omega}^{\mathrm{x}}}
\Bigl\{
\mathcal L(G,\mathcal I_{\mathrm{x}};\mathcal D_{\mathrm{x}})
-\lambda_G\|M^G\|_0
\Bigr\}.
\end{equation}
This stage estimates the outcome distribution under behavior interventions, corresponding to $P(\mathcal Y\mid do(\mathcal X),\mathcal T)$. In both stages, the likelihood of each rollout is evaluated only on the nodes associated with behaviors present in that rollout. The learned subgraphs $\widehat G_{\mathrm{s}}$ and $\widehat G_{\mathrm{x}}$ are subsequently combined into the final causal graph $\widehat G$, with edges among behavior nodes from $\widehat G_{\mathrm{s}}$ and edges into the outcome node from $\widehat G_{\mathrm{x}}$. Therefore, $\widehat G$ remains acyclic and represents the full skill–behavior–outcome pathway.

\subsection{Skill Attribution via the Learned Causal Graph}\label{subsec:attribution}

With the learned causal graph $\widehat G$, attribution can be performed in either a post-hoc or pre-hoc setting. The estimated mechanisms are defined as:
\begin{equation}\label{eq:learned_distributions}
\begin{aligned}
\widehat h_X(\boldsymbol x\mid A,\boldsymbol t)
&:=
\widehat P_{\mathrm{s}}\!\left(\mathcal X=\boldsymbol x\mid do(\mathcal S=s_A),\mathcal T=\boldsymbol t\right),\\
\widehat h_Y(\boldsymbol x;\boldsymbol t)
&:=
\widehat P_{\mathrm{x}}\!\left(\mathcal Y=1\mid do(\mathcal X=\boldsymbol x),\mathcal T=\boldsymbol t\right).
\end{aligned}
\end{equation}
Here $\widehat h_X$ represents the behavior distribution induced by a skill configuration, while $\widehat h_Y$ denotes the success probability induced by a behavior configuration. These mechanisms yield a model-based estimate of the target success rate $\mu(A;t)$ from Eq.~\eqref{eq:problem_attr_target}:
\begin{equation}\label{eq:estimated_mu}
\widehat\mu(A;t)
:=
\mathbb E_{\boldsymbol x\sim \widehat h_X(\cdot\mid A,\boldsymbol t)}
\left[
\widehat h_Y(\boldsymbol x;\boldsymbol t)
\right].
\end{equation}
For a chunk $c$, both usage modes estimate its effect under the given background configuration $A$.

\begin{itemize}
    \item \textbf{Post-hoc attribution.} When an executed behavior configuration $\boldsymbol x$ is available, attribution leverages the observed execution to localize the chunk effect. Let $x_i$ denote the observed value of the $i$-th behavior feature, and let $\widehat h_{X_i}(a\mid A,\boldsymbol t):=\sum_{\boldsymbol x':x'_i=a}\widehat h_X(\boldsymbol x'\mid A,\boldsymbol t)$ denote the marginal probability that this feature takes value $a$. Let $\boldsymbol x_{i\leftarrow 1-x_i}$ denote the configuration obtained by flipping a node $x_i$ while subject to physical feasibility. The post-hoc effect is defined as:
    \begingroup
    \small
    \begin{equation}\label{eq:posthoc_effect}
    \begin{aligned}
    \hat\delta_{ci}^{X}(A;\boldsymbol x,\boldsymbol t)
    &=
    \widehat h_{X_i}(x_i\mid A\cup\{c\},\boldsymbol t)
    -
    \widehat h_{X_i}(x_i\mid A,\boldsymbol t),\\
    \hat\delta_i^{Y}(\boldsymbol x;\boldsymbol t)
    &=
    \widehat h_Y(\boldsymbol x;\boldsymbol t)
    -
    \widehat h_Y(\boldsymbol x_{i\leftarrow 1-x_i};\boldsymbol t),\\
    \hat v_c^{\mathrm{post}}(A;t,&\boldsymbol x)
    =
    \sum_i
    \hat\delta_{ci}^{X}(A;\boldsymbol x,\boldsymbol t)
    \hat\delta_i^{Y}(\boldsymbol x;\boldsymbol t).
    \end{aligned}
    \end{equation}
    \endgroup
    Here $\hat\delta_{ci}^{X}(A;\boldsymbol x,\boldsymbol t)$ measures how chunk $c$ alters the probability of the observed behavior, whereas $\hat\delta_i^{Y}(\boldsymbol x;\boldsymbol t)$ measures how that specific behavior impacts task success. The resulting $\hat v_c^{\mathrm{post}}$ provides a qualitative diagnostic on the sign of $v_c(A;t)$ rather than a fully calibrated magnitude, indicating whether chunk $c$ facilitates or hinders success through behavior mediators.

    \item \textbf{Pre-hoc attribution.} When no executed trajectory is available, attribution first predicts the behavior distribution induced by each skill configuration and then propagates it to the final outcome. The pre-hoc effect is given by:
    \begin{equation}\label{eq:prehoc_effect}
    \hat v_c^{\mathrm{pre}}(A;t)
    =
    \widehat\mu(A\cup\{c\};t)-\widehat\mu(A;t).
    \end{equation}
    Given accurate mechanism models, this counterfactual contrast directly estimates the quantitative utility $v_c(A;t)$ defined in Eq.~\eqref{eq:problem_attr_target}. Also, the post-hoc effect in Eq.~\eqref{eq:posthoc_effect} equals this pre-hoc effect when $\widehat h_Y$ is additive over behavior nodes and is its first-order approximation otherwise.
\end{itemize}

In summary, given a skill configuration $A$ and target task $t$, SACD computes either $\hat v_c^{\mathrm{post}}(A;t,\boldsymbol x)$ or $\hat v_c^{\mathrm{pre}}(A;t)$, depending on whether an execution trajectory is available. Figure~\ref{fig:framework} illustrates the overall framework.

\begin{figure*}[t]
    \centering
    \includegraphics[width=0.9\textwidth]{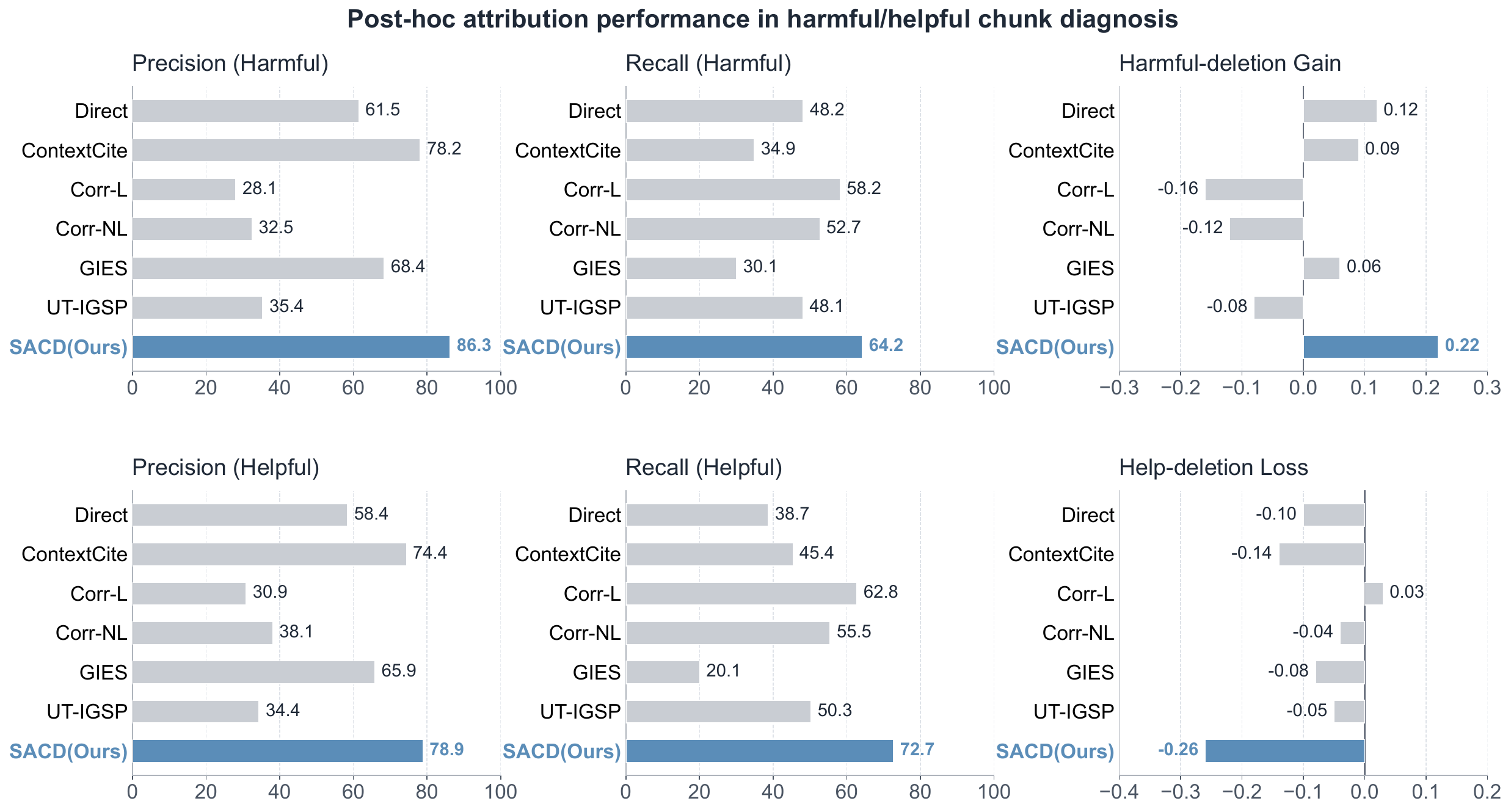}
    \caption{Post-hoc attribution performance in harmful/helpful chunk diagnosis on ALFWorld. \textit{Precision} measures whether chunks diagnosed as harmful/helpful indeed exhibit the corresponding sign. \textit{Recall} quantifies the proportion of ground-truth harmful/helpful chunks identified. \textit{Harmful-deletion gain} measures the success-rate improvement after removing diagnosed harmful chunks, whereas \textit{helpful-deletion loss} measures the decrease after removing diagnosed helpful chunks.}
    \label{fig:method_metric_comparison}
    \end{figure*}

\section{Experiments}

This section outlines the experimental setup and evaluates SACD across two different inference settings.

\subsection{Experimental Setup}

This subsection briefly describes the benchmarks, intervention data, and baseline methods used in the experiments. Please refer to Appendix~B for more details.

\paragraph{Benchmarks and intervention data.}

Attribution experiments are conducted on four agent benchmarks: ALFWorld~\cite{shridhar2021alfworld}, BabyAI~\cite{chevalier2019babyai}, $\tau$-bench~\cite{yao2024taubench}, and AppWorld~\cite{trivedi2024appworld}, covering household planning, navigation, customer service, and tool use. For each benchmark, tasks are categorized by the required skills, and a task-specific skill document is authored for each category. Each document is then segmented into distinct semantic chunks. Dataset-specific statistics are summarized in Table~\ref{tab:datasets} in Appendix~B. The underlying agent is driven by the Qwen2.5-32B model with a temperature of 0.5, interacting with the environments via a ReAct-style prompt. To reduce randomness, each sampled rollout for training is collected across ten distinct random seeds. Ground-truth chunk effects are estimated with 50 random seeds, and a chunk is labeled neutral when $|v_c(A;t)|\le 0.1$. For SACD optimization, we use Adam with a learning rate of $10^{-3}$ and set the graph-sparsity regularization coefficient $\lambda_G$ to $10^{-3}$.

\paragraph{Baselines.}
We compare SACD with three baseline families. Graph-free baselines include \textit{ContextCite}, which fits a sparse linear surrogate over context ablations to approximate response probability~\cite{cohenwang2024contextcite}, and \textit{Direct}, which scores each chunk by raw include-exclude differences in behavior probabilities and success rates. Correlation-based baselines remove causal discovery and condition each node on all other nodes with either linear (\textit{Corr-L}) or non-linear (\textit{Corr-NL}) mechanisms. Causal-graph baselines replace SACD's DCDI-style joint structure-mechanism learning with causal structure discovery using \textit{GIES}~\cite{hauser2012gies} or \textit{UT-IGSP}~\cite{squires2020utigsp}, followed by separate mechanism estimation.

\begin{figure*}[t]
    \centering
    \includegraphics[width=0.85\textwidth]{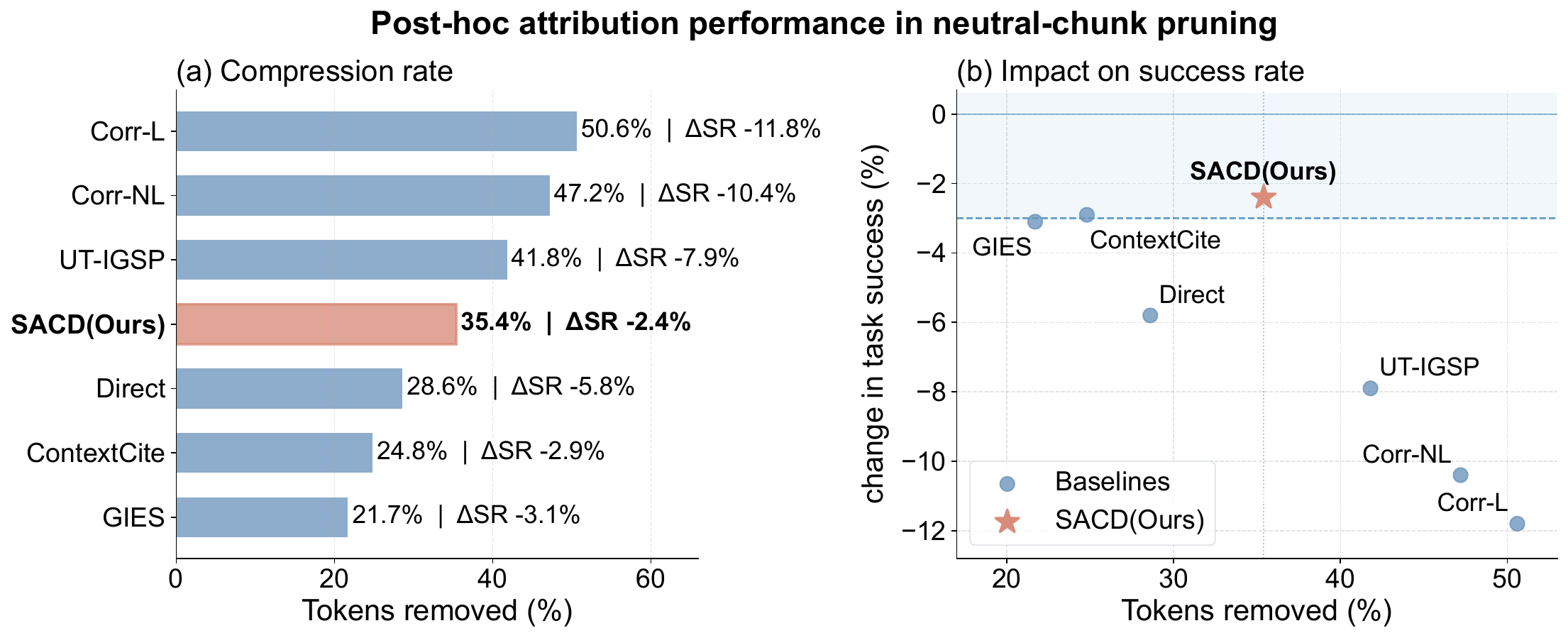}
    \caption{Post-hoc attribution performance in neutral-chunk pruning on ALFWorld. \textit{Tokens removed} measures compression rates, while $\Delta$\textit{SR} denotes the resulting change in task success rates after removing chunks diagnosed as neutral or low-effect.}
    \label{fig:token_saving_tradeoff}
    \end{figure*}

\subsection{Experimental Analysis}

The evaluation covers two inference settings: (i) post-hoc attribution, which diagnoses chunk effects through the observed rollout; and (ii) pre-hoc attribution, which predicts the behavior distribution and the success probability before execution.

\subsubsection{Post-hoc Attribution}

These experiments evaluate the ability of different methods to recover the direction of chunk effects given an observed rollout.

\textit{Harmful/helpful chunk diagnosis.}
Each chunk in a given skill document can be diagnosed as helpful, harmful, or neutral with respect to the final task outcome. Figure~\ref{fig:method_metric_comparison} compares chunk effect estimation across methods on ALFWorld. SACD achieves the highest precision while maintaining strong recall, yielding the most significant harmful-deletion gain (+22$\%$) and helpful-deletion loss (-26$\%$) in task success rate. In contrast, methods with low precision can produce deletion effects in the wrong direction. For example, Corr-L yields a negative harmful-deletion gain (-16$\%$), meaning that deleting the chunks it identifies as harmful actually reduces success. Methods with low recall may identify the effect direction correctly for some chunks, but their realized impact is much weaker. For instance, GIES detects about 30$\%$ of harmful chunks and yields only a 6$\%$ gain.

\textit{Neutral-chunk pruning.}
Beyond perturbing harmful and helpful chunks, Figure~\ref{fig:token_saving_tradeoff} evaluates the impact of pruning neutral chunks, measuring the resulting compression against the change in task success rate. SACD achieves the most desirable trade-off, reaching a compression rate of 35.4$\%$ with a minimal success-rate change within 2.4$\%$. ContextCite maintains a similarly small success loss but removes only 24.8$\%$ of tokens, revealing a conservative neutral set. In contrast, methods with lower precision achieve higher compression only at the expense of task success. Table~\ref{tab:deletion_other_benchmarks} in Appendix~B reports the same post-hoc attribution metrics on BabyAI, $\tau$-bench, and AppWorld, where SACD consistently outperforms all baselines.

\subsubsection{Pre-hoc Attribution}

These experiments evaluate whether a method can accurately predict the induced behavior and outcome distributions when real trajectories are unavailable. They further assess whether such predictions, trained on seen tasks, can generalize to similar but unseen tasks.

\textit{Skill-to-behavior \& Behavior-to-outcome prediction.}
Figure~\ref{fig:skill_behavior_missingness} in Appendix~B reports the chain total variation distance, which measures the distributional gap between predicted and true behavior chains across methods. The results highlight the benefits of accurate causal attribution, particularly under imperfect interventions. Specifically, as the incompleteness of skill-level intervention data increases, SACD consistently yields the smallest distance. Corr-NL is competitive when data are nearly complete, but deteriorates sharply as interventions become scarce. Figure~\ref{fig:behavior_outcome_accuracy} in Appendix~B shows the predicted-vs.-true outcome accuracy as the completeness of behavior-level intervention data varies. SACD maintains almost perfect accuracy up to 50$\%$ missing interventions and retains nearly 0.95 accuracy even at 85$\%$ missingness. In contrast, correlation-based methods (Corr-L and Corr-NL) degrade noticeably as intervention coverage decreases, since they tend to memorize seen configurations, making them vulnerable when sparse interventions fail to cover the full state space.

\textit{Unseen task generalization.}
To evaluate generalization to similar but unseen tasks, we train models on a set of tasks (e.g.,\ \textit{clean the apple / pan and put it on countertop / shelf}) while holding out one task of the same type for testing (e.g.,\ \textit{clean the plate and put it on sidetable}). Figure~\ref{fig:task_extrapolation} in Appendix~B shows that SACD achieves more accurate behavior and outcome predictions than Corr-NL and the \textit{Nearest} baseline, which directly reuses the learned causal graph from the most similar task in the training pool. For instance, SACD can identify that illustrative trajectories toward a countertop may hinder performance in a shelf-navigation task, whereas the \textit{Nearest} baseline can mistakenly assume that going to a shelf and going to a countertop in the same kitchen is more similar than going to a wardrobe in the bedroom. Therefore, SACD generalizes beyond specific training tasks rather than merely copying estimates from semantically similar tasks or fitting surface correlations within the training set.

\section{Conclusion}

This paper investigates a critical yet under-explored question in skill-augmented LLM agents: which individual chunks in a retrieved skill document causally impact task performance, and through which behavioral pathways this impact manifests. The proposed SACD framework learns a heterogeneous causal graph from interventional rollouts, providing behavior-mediated attribution for skill chunks. Experiments show that SACD achieves higher accuracy in both post-hoc diagnosis and pre-hoc prediction. These results highlight that a jointly learned, behavior-mediated causal structure is essential for accurate and interpretable skill attribution. Future work includes designing more sample-efficient intervention strategies to reduce execution cost, expanding the behavior layer to open-ended action spaces, and integrating SACD into automated skill management pipelines to enable self-improving skill libraries.

\section*{Acknowledgments}
This work was supported in part by the National Science Foundation (NSF) under Grant Nos. 2432418 and 2414115, and a Sony Research Award. The content is solely the responsibility of the authors and does not necessarily represent the official views of the NSF or other funding organizations.

\bibliography{related_work}

\section{Appendix A: Theoretical Analysis}

This section states population-level conditions under which the causal value function used by SACD is identifiable from interventional rollout data. The goal is not to claim unique recovery of every edge in the learned graph, but to show that the behavior-mediated attribution functional is well defined under the constrained causal model. Following the main text, $t$ denotes the target task, $\boldsymbol t$ denotes its embedding, and $\mu(A;t)$ denotes the expected task success under skill configuration $s_A$. Whenever the task node is conditioned on in a distribution, we write $\mathcal T=\boldsymbol t$.

\begin{assumption}[Complete Behavioral Mediation]\label{ass:mediation}
The behavior layer $\mathcal X$ captures every post-configuration channel through which the skill nodes $\mathcal S$ causally influence the outcome node $\mathcal Y$.\footnote{This assumption is supported by a mediation check. Adding $\mathcal S$ as an input improves the prediction of $\mathcal Y$ from $\mathcal T$, whereas it yields no further gain when $\mathcal Y$ is predicted from $(\mathcal X,\mathcal T)$.} Formally, for all chunk configurations $s_A \in \{0,1\}^m$, all behavior configurations $\boldsymbol{x}$, and all task embeddings $\boldsymbol t$, the joint intervention satisfies
\begin{equation}
\begin{aligned}
    &P(\mathcal Y=1 \mid do(\mathcal S=s_A), do(\mathcal X=\boldsymbol{x}), \mathcal T=\boldsymbol t)\\
    &\quad =
    P(\mathcal Y=1 \mid do(\mathcal X=\boldsymbol{x}), \mathcal T=\boldsymbol t).
\end{aligned}
\end{equation}
\end{assumption}

\begin{assumption}[Interventional Identifiability and Structural Sufficiency]\label{ass:dcdi_identifiability}
The interventional causal discovery setting satisfies the regularity and coverage conditions of DCDI~\cite{brouillard2020dcdi}, specialized to the constrained graph space $\mathcal G_\Omega$ and its two stage-specific restrictions $\mathcal G_{\Omega}^{\mathrm{s}}$ and $\mathcal G_{\Omega}^{\mathrm{x}}$:
\begin{enumerate}
    \item \textbf{Causal Sufficiency:} There are no unobserved common causes affecting any pair of variables in the full node set $\mathcal{V} = \{\mathcal T\} \cup \{\mathcal S_1,\ldots,\mathcal S_m\} \cup \{\mathcal X_1,\ldots,\mathcal X_q\} \cup \{\mathcal Y\}$.
    \item \textbf{Model Correctness and Regularity:} The conditional densities of non-target nodes lie in the DCDI density family and satisfy the DCDI regularity conditions for interventional likelihood comparison, including strict positivity, finite differential entropy, and interventional faithfulness~\cite{brouillard2020dcdi}.
    \item \textbf{Sufficient Interventional Coverage:} The known-target labels $\mathcal I_{\mathrm{s}}$ and $\mathcal I_{\mathrm{x}}$ provide enough coverage to identify the interventional mechanisms needed for $P(\mathcal X\mid do(\mathcal S),\mathcal T)$ and $P(\mathcal Y\mid do(\mathcal X),\mathcal T)$, even when each stage-specific DAG is only identified up to its interventional Markov equivalence class (I-MEC) within the corresponding constrained graph space~\cite{brouillard2020dcdi,hauser2012gies,yang2018equivalence}. The evaluated chunk and behavior configurations are assumed to lie in the support covered by the intervention design or by the correctly specified structural mechanisms.
\end{enumerate}
\end{assumption}

Under these assumptions, the population counterparts of the learned mechanisms in Eq.~\eqref{eq:learned_distributions} are
\begin{equation}\label{eq:population_mechanisms}
\begin{aligned}
h_X(\boldsymbol x\mid A,\boldsymbol t)
&:=
P_{\mathrm{s}}\!\left(\mathcal X=\boldsymbol x\mid do(\mathcal S=s_A),\mathcal T=\boldsymbol t\right),\\
h_Y(\boldsymbol x;\boldsymbol t)
&:=
P_{\mathrm{x}}\!\left(\mathcal Y=1\mid do(\mathcal X=\boldsymbol x),\mathcal T=\boldsymbol t\right).
\end{aligned}
\end{equation}
They induce the population value function
\begin{equation}\label{eq:population_mu}
\mu(A;t)
:=
\mathbb E_{\boldsymbol x\sim h_X(\cdot\mid A,\boldsymbol t)}
\left[
h_Y(\boldsymbol x;\boldsymbol t)
\right],
\end{equation}
which is the population counterpart of Eq.~\eqref{eq:estimated_mu}.

\begin{theorem}[Identifiability of Causal Attribution]\label{thm:identifiability}
Under Assumptions \ref{ass:mediation} and \ref{ass:dcdi_identifiability}, given correct skill-level and behavior-level intervention labels and sufficient support for the evaluated chunk configurations, the task-conditional causal value function
\begin{equation}
    \mu(A;t) = P(\mathcal Y=1 \mid do(\mathcal S=s_A), \mathcal T=\boldsymbol t)
\end{equation}
is uniquely identifiable for each chunk subset $A \subseteq \mathcal{M}$ and each task embedding $\boldsymbol t$. Consequently, for every background subset $A\subseteq\mathcal{M}\setminus\{c\}$ and every task embedding $\boldsymbol t$, the configuration-specific chunk utility
\begin{equation}
    v_c(A;t)
    =
    \mu(A\cup\{c\};t)-\mu(A;t),
\end{equation}
the population counterpart of the pre-hoc estimator in Eq.~\eqref{eq:prehoc_effect}, is uniquely identifiable. For an observed behavior configuration $\boldsymbol x$, the population counterparts of the post-hoc factors in Eq.~\eqref{eq:posthoc_effect} are also identifiable as functions of $h_X$ and $h_Y$.
\end{theorem}

\begin{proof}
Fix a target task $t$ and its embedding $\boldsymbol t$. For any subset of skill chunks $A \subseteq \mathcal{M}$, the task-conditional value function is the interventional success probability $\mu(A;t) = P(\mathcal Y=1 \mid do(\mathcal S=s_A), \mathcal T=\boldsymbol t)$. Decomposing the post-intervention distribution over the intermediate behavior layer $\mathcal X$ gives
\begin{equation}\label{eq:nu_expand}
\begin{aligned}
    \mu(A;t)\!
    &=
    \int
    P\!\left(
    \mathcal Y=1 \mid do(\mathcal S=s_A),
    \mathcal X=\boldsymbol{x},
    \mathcal T=\boldsymbol t
    \right)\\
    &\quad
    h_X(\boldsymbol{x}\mid A,\boldsymbol t)\,d\boldsymbol{x},
\end{aligned}
\end{equation}
where $h_X(\cdot\mid A,\boldsymbol t)$ denotes the density (or mass function) of $\mathcal X$ under $do(\mathcal S=s_A)$ and $\mathcal T=\boldsymbol t$.

Under causal sufficiency and the structural constraints in $\mathcal G_\Omega$, no unobserved confounding remains between the behavior layer $\mathcal X$ and the outcome node $\mathcal Y$, and the relevant non-task parents of $\mathcal Y$ are contained in $\mathcal X$. Together with Complete Behavioral Mediation in Assumption~\ref{ass:mediation}, this justifies replacing the skill-specific outcome response by the behavior-intervention response in the g-formula sense:
\begin{equation}\label{eq:mediation_reduce}
\begin{aligned}
    &P(\mathcal Y=1 \mid do(\mathcal S=s_A), \mathcal X=\boldsymbol{x}, \mathcal T=\boldsymbol t)\\
    &\quad =
    P(\mathcal Y=1 \mid do(\mathcal X=\boldsymbol{x}), \mathcal T=\boldsymbol t)
    \eqqcolon
    h_Y(\boldsymbol{x};\boldsymbol t).
\end{aligned}
\end{equation}
Substituting Eq.~\eqref{eq:mediation_reduce} into Eq.~\eqref{eq:nu_expand} yields the mediated decomposition
\begin{equation}\label{eq:vA_decomp}
    \mu(A;t) = \int h_Y(\boldsymbol{x};\boldsymbol t)\, h_X(\boldsymbol{x}\mid A,\boldsymbol t)\,d\boldsymbol{x}.
\end{equation}
This is the population version of the model-based estimate in Eq.~\eqref{eq:estimated_mu}.

\paragraph{Step 1: Identifiability of $h_X(\cdot\mid A,\boldsymbol t)$ and $h_Y(\boldsymbol x;\boldsymbol t)$.}
Assumption~\ref{ass:dcdi_identifiability} instantiates the DCDI known-target interventional setting of~\citet{brouillard2020dcdi}. Eqs.~\eqref{eq:skill_dcdi_objective}--\eqref{eq:behavior_dcdi_objective} are the finite-data objectives used by SACD for the two stages. At the corresponding population optimum and under correct specification, the DCDI score selects graphs in the appropriate I-MEC and identifies the invariant conditional mechanisms shared across regimes for non-target nodes~\cite{brouillard2020dcdi}. This population characterization is applied separately to the two intervention families.

\emph{(i) Skill-to-behavior distribution.}
On regimes $(\mathcal D_{\mathrm{s}},\mathcal I_{\mathrm{s}})$, the intervention targets lie in $\mathcal S$. Hence the invariant mechanisms for nodes in $\mathcal X$ identify the skill-to-behavior interventional distribution used in Eq.~\eqref{eq:learned_distributions}:
\begin{equation}\label{eq:hX_id}
h_X(\boldsymbol x\mid A,\boldsymbol t)
=
P_{\mathrm{s}}\!\left(\mathcal X=\boldsymbol x\mid do(\mathcal S=s_A),\mathcal T=\boldsymbol t\right).
\end{equation}
This distribution is identifiable for configurations covered by the intervention support. When the configuration $s_A$ is observed in $\mathcal D_{\mathrm{s}}$, Eq.~\eqref{eq:hX_id} coincides with the empirical rollout law. Otherwise it relies on composing the correctly specified recovered mechanisms along $\widehat G_{\mathrm{s}}$.

\emph{(ii) Behavior-to-outcome mechanism.}
On regimes $(\mathcal D_{\mathrm{x}},\mathcal I_{\mathrm{x}})$, the intervention targets lie in $\mathcal X$ and $\mathcal Y$ is never a target. Hence the invariant outcome mechanism identified from non-target regimes represents the outcome response under behavior interventions:
\begin{equation}\label{eq:nu_y_id}
h_Y(\boldsymbol{x};\boldsymbol t)
=
P_{\mathrm{x}}\!\left(\mathcal Y=1\mid do(\mathcal X=\boldsymbol x),\mathcal T=\boldsymbol t\right).
\end{equation}

\paragraph{Step 2: Identifiability of $\mu(A;t)$.}
Because the skill-to-behavior distribution $h_X(\cdot\mid A,\boldsymbol t)$ and the behavior-to-outcome response $h_Y(\boldsymbol x;\boldsymbol t)$ in Eq.~\eqref{eq:vA_decomp} are identified by Eqs.~\eqref{eq:hX_id}--\eqref{eq:nu_y_id}, their composition is identified:
\begin{equation}\label{eq:nu_id}
\mu(A;t)
=
\int h_Y(\boldsymbol{x};\boldsymbol t)\, h_X(\boldsymbol{x}\mid A,\boldsymbol t)\,d\boldsymbol{x},
\qquad
\forall\, A\subseteq\mathcal{M}.
\end{equation}
This is exactly the population counterpart of the model-based estimator in Eqs.~\eqref{eq:learned_distributions}--\eqref{eq:estimated_mu}.

\paragraph{Step 3: Identifiability of $v_c(A;t)$ under a given configuration.}
For any background $A\subseteq\mathcal{M}\setminus\{c\}$, Eq.~\eqref{eq:nu_id} applied to $A\cup\{c\}$ and $A$ yields
\begin{equation}\label{eq:delta_id}
\begin{aligned}
v_c(A;t)
&=
\mu(A\cup\{c\};t)-\mu(A;t)\\
&=
\int h_Y(\boldsymbol{x};\boldsymbol t)\,
\left[
h_X(\boldsymbol{x}\mid A\cup\{c\},\boldsymbol t)\right.\\
&\qquad\left.
-
h_X(\boldsymbol{x}\mid A,\boldsymbol t)
\right]\,d\boldsymbol{x}.
\end{aligned}
\end{equation}
Thus $v_c(A;t)$ is an identifiable functional of two identifiable interventional laws and is the population target estimated by $\hat v_c^{\mathrm{pre}}(A;t)$.

\paragraph{Step 4: Identifiability of post-hoc diagnostic factors.}
For an observed binary behavior configuration $\boldsymbol x$, define the population analogues of Eq.~\eqref{eq:posthoc_effect} as
\begin{equation}\label{eq:posthoc_population}
\begin{aligned}
\delta_{ci}^{X}(A;\boldsymbol x,\boldsymbol t)
&=
h_{X_i}(x_i\mid A\cup\{c\},\boldsymbol t)
-
h_{X_i}(x_i\mid A,\boldsymbol t),\\
\delta_i^{Y}(\boldsymbol x;\boldsymbol t)
&=
h_Y(\boldsymbol x;\boldsymbol t)
-
h_Y(\boldsymbol x_{i\leftarrow 1-x_i};\boldsymbol t).
\end{aligned}
\end{equation}
Here $h_{X_i}$ is the marginal of $h_X$ on behavior node $\mathcal X_i$. Since $h_X$ and $h_Y$ are identifiable, both factors and their product-sum diagnostic are identifiable. As stated in the main text, this post-hoc quantity localizes the sign of the chunk effect along observed behavior mediators, while the calibrated interventional utility remains $v_c(A;t)$. Empirically, the post-hoc effect of SACD in Eq.~\eqref{eq:posthoc_effect} agrees in sign with the pre-hoc effect in Eq.~\eqref{eq:prehoc_effect} in 92$\%$ of cases on ALFWorld.
\end{proof}

\section{Appendix B: Supplementary Experiment Results}
This appendix provides the supplementary experiment settings and results.

\paragraph{Benchmark Statistics} Table~\ref{tab:datasets} summarizes the dataset-level statistics of the four agent benchmarks used in the experiments.

\paragraph{Ground-truth Data Collection} Across benchmarks, the ground-truth effects are estimated from rollouts sampled with 50 random seeds. For each benchmark, we collected 50 task--skill-document examples in which the relevant skill chunks have negative effects on the task, and 50 examples in which the relevant skill chunks have positive effects.

\begin{figure}[!tbp]
    \centering
    \includegraphics[width=0.97\columnwidth]{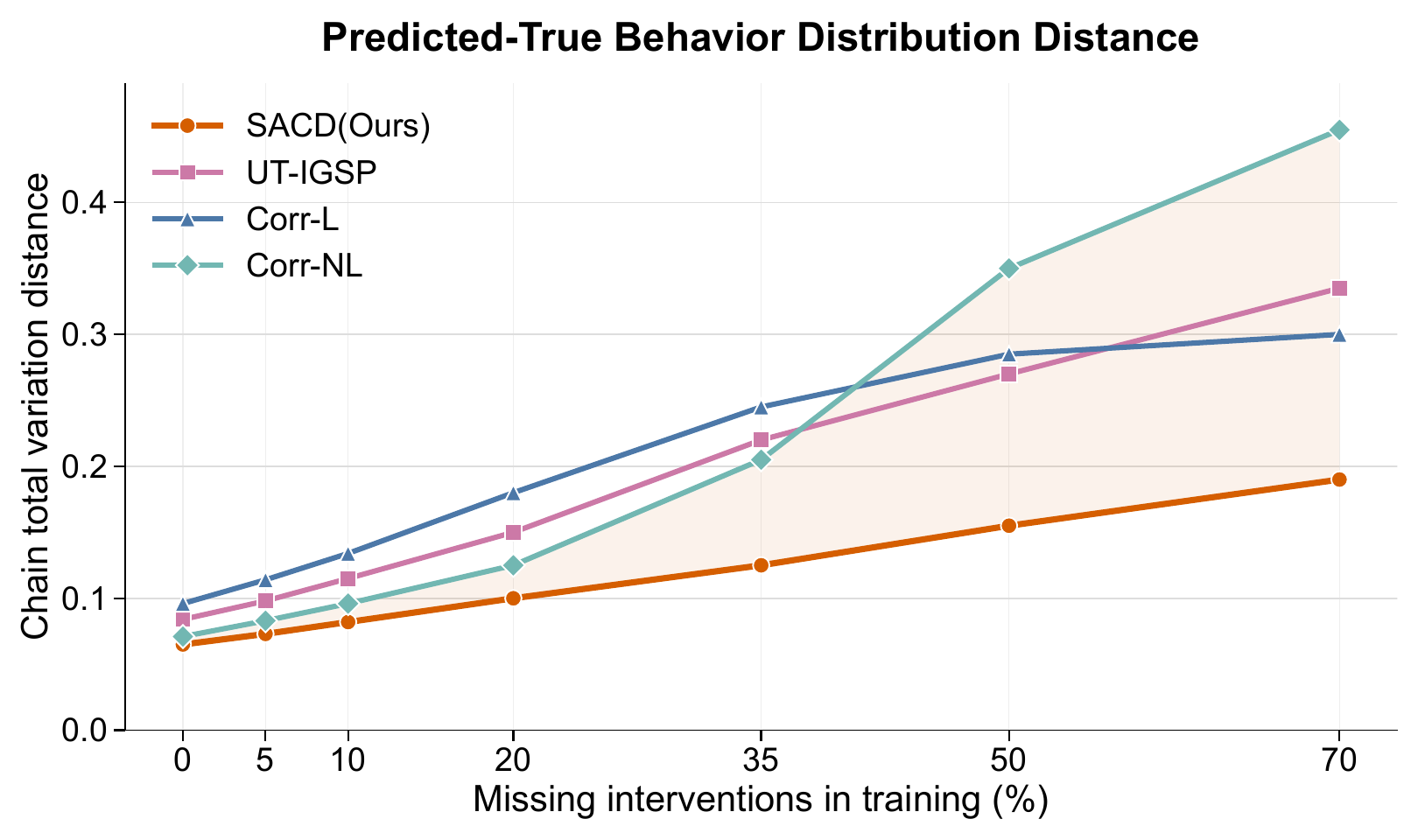}
    \caption{Predicted-vs.-true behavior distribution distance under incomplete skill-level intervention coverage. Chain total variation distance (lower is better) is plotted against the percentage of missing interventions.}
    \label{fig:skill_behavior_missingness}
    \end{figure}

\begin{figure}[!tbp]
    \centering
    \includegraphics[width=0.97\columnwidth]{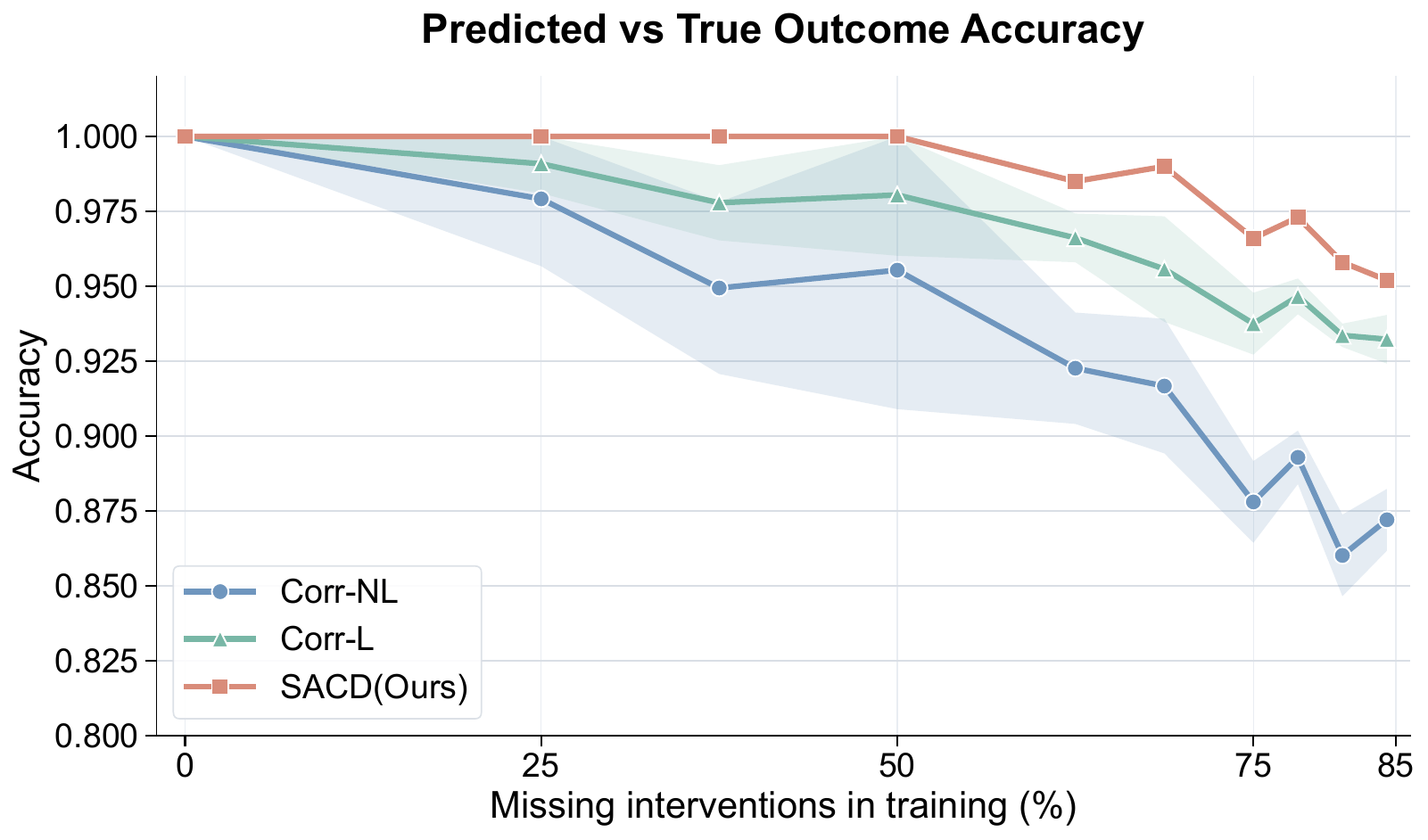}
    \caption{Predicted-vs.-true outcome accuracy under incomplete behavior-level intervention coverage. Accuracy is reported against varying percentages of missing behavior-level training interventions.}
    \label{fig:behavior_outcome_accuracy}
    \end{figure}

\begin{figure*}[!t]
    \centering
    \includegraphics[width=0.78\textwidth]{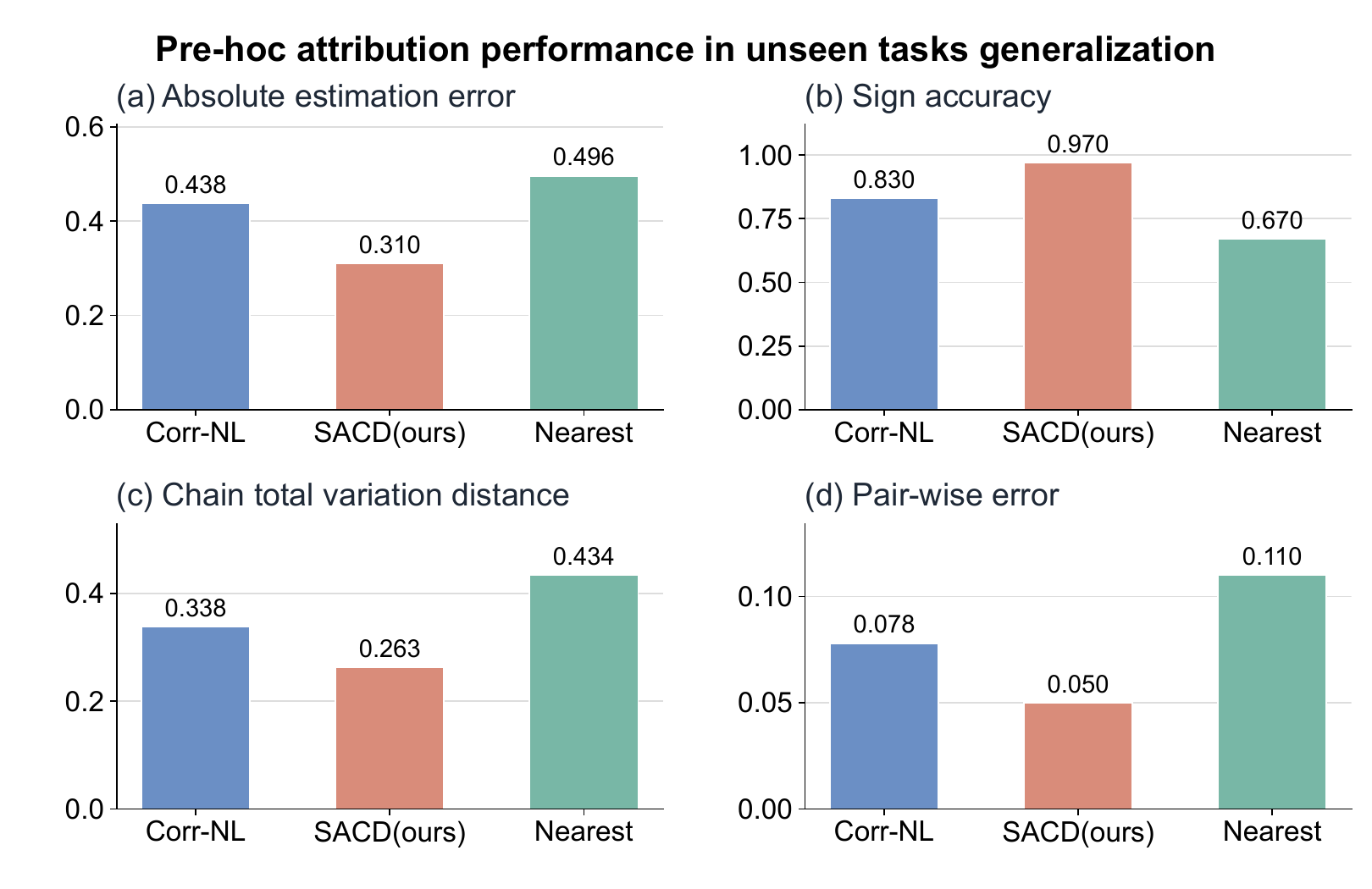}
    \caption{Generalization to tasks unseen during training. Absolute estimation error and sign accuracy assess outcome-node effect estimates, whereas chain total variation~(chain TV) distance and pairwise error measure predicted behavior-trajectory distributions. Lower is better for all metrics except sign accuracy.}
    \label{fig:task_extrapolation}
    \end{figure*}

\paragraph{Supplementary Figures.} Figure~\ref{fig:skill_behavior_missingness} shows the predicted-vs.-true behavior distribution distance under incomplete skill-level intervention coverage on ALFWorld, and Figure~\ref{fig:behavior_outcome_accuracy} shows the predicted-vs.-true outcome accuracy under incomplete behavior-level intervention coverage on ALFWorld. Figure~\ref{fig:task_extrapolation} shows the generalization to tasks unseen during training on ALFWorld. In the unseen-task generalization setting, the model is trained on a set of tasks within a category while holding out one task of the same type for testing. To support transfer, specific target objects and receptacles are abstracted into parameters, allowing generalized behaviors, e.g., \textit{pick up the \textless target object\textgreater}, to be shared across training and testing tasks.

\paragraph{Supplementary post-hoc attribution evaluation.} Table~\ref{tab:deletion_other_benchmarks} reports the post-hoc attribution performance on BabyAI, $\tau$-bench, and AppWorld benchmarks. The trend is consistent with ALFWorld. SACD gives the strongest harmful-deletion gains and helpful-deletion losses, showing that its attributed signs are more accurate. ContextCite is more conservative, with smaller deletion effects and lower token savings. Corr-NL and UT-IGSP remove more text on several benchmarks, but their larger success drops suggest that useful chunks are often misclassified as neutral.

\begin{table*}[!t]
    \centering
    \caption{Dataset statistics of the four agent benchmarks. Each task category is paired with one skill document segmented into $m$ semantic chunks. All interventional data are collected independently per task with 10 random seeds per configuration. Behavior types are counted per task on average as concrete behaviors observed in sampled rollouts. For $\tau$-bench and AppWorld, each behavior is represented by an API call together with its concrete argument values, and thus two calls to the same API with different arguments are counted as two behavior types. The resulting concrete behaviors form the action pool used for behavior-level interventions. The interventional pool is shared by all compared methods.}
    \label{tab:datasets}
    \setlength{\tabcolsep}{5pt}
    \renewcommand{\arraystretch}{0.95}
    \begin{tabular}{@{}lcccc@{}}
    \toprule
     & ALFWorld & BabyAI & $\tau$-bench & AppWorld \\
    \midrule
    Task categories & 6 & 6 & 8 & 4 \\
    Tasks (per category) & 8 & 8 & 5 & 6 \\
    Tasks (total) & 48 & 48 & 40 & 24 \\
    Behavior types (per task) & 14 & 7 & 12 & 16 \\
    Skill documents & 6 & 6 & 8 & 4 \\
    Skill chunks (per document) & 11 & 7 & 6 & 10 \\
    Skill cells (per task) & 24 & 16 & 14 & 22 \\
    Behavior cells (per task) & 41 & 20 & 35 & 47 \\
    \bottomrule
    \end{tabular}
    \end{table*}

\begin{table*}[!t]
\centering
\caption{Post-hoc attribution performance on BabyAI, $\tau$-bench, and AppWorld. Harmful deletion
gain and helpful deletion loss report the change in task success rate after removing the chunks
predicted as harmful or helpful, respectively. The last two columns report the token saving from
pruning neutral chunks and the resulting success-rate change $\Delta$SR.}
\label{tab:deletion_other_benchmarks}
\small
\setlength{\tabcolsep}{4pt}
\renewcommand{\arraystretch}{0.95}
\begin{tabular}{@{}llcccc@{}}
\toprule
Benchmark & Method & Harmful del.\ gain $\uparrow$ & Helpful del.\ loss $\downarrow$ & Tokens removed (\%) & $\Delta$SR (\%) \\
\midrule
\multirow{5}{*}{BabyAI}
 & ContextCite & 0.08 & -0.12 & 22.5 & -2.2 \\
 & Corr-NL & -0.07 & -0.05 & 43.6 & -7.4 \\
 & GIES & 0.09 & -0.10 & 20.4 & -2.7 \\
 & UT-IGSP & 0.02 & -0.08 & 36.1 & -4.8 \\
 & SACD (Ours) & \textbf{0.18} & \textbf{-0.21} & 30.2 & \textbf{-1.6} \\
\midrule
\multirow{5}{*}{$\tau$-bench}
 & ContextCite & 0.10 & -0.15 & 19.3 & -3.4 \\
 & Corr-NL & -0.14 & -0.03 & 44.9 & -12.6 \\
 & GIES & 0.04 & -0.06 & 17.5 & -4.1 \\
 & UT-IGSP & -0.06 & -0.07 & 38.2 & -9.3 \\
 & SACD (Ours) & \textbf{0.24} & \textbf{-0.29} & 27.6 & \textbf{-2.8} \\
\midrule
\multirow{5}{*}{AppWorld}
 & ContextCite & 0.07 & -0.11 & 23.9 & -3.6 \\
 & Corr-NL & -0.10 & -0.06 & 45.4 & -9.8 \\
 & GIES & 0.03 & -0.05 & 22.1 & -3.9 \\
 & UT-IGSP & -0.12 & -0.04 & 40.6 & -8.7 \\
 & SACD (Ours) & \textbf{0.17} & \textbf{-0.22} & 32.8 & \textbf{-3.1} \\
\bottomrule
\end{tabular}
\end{table*}

\paragraph{Supplementary pre-hoc attribution evaluation.} Table~\ref{tab:prehoc_other_benchmarks} reports the pre-hoc attribution performance on BabyAI, $\tau$-bench, and AppWorld benchmarks. SACD also remains strongest before observing a rollout, obtaining lower effect estimation error, higher sign accuracy, and smaller behavior-distribution distances. The margin is modest on BabyAI, where the behavior vocabulary is compact, but grows on $\tau$-bench and AppWorld as tool-use and workflow dependencies become denser. This supports the conclusion of the main text that joint causal discovery and mechanism learning improve pre-execution attribution under sparse intervention coverage.

\begin{table*}[!t]
\centering
\caption{Pre-hoc attribution performance on BabyAI, $\tau$-bench, and AppWorld. Absolute estimation error (abbreviated as Effect MAE) and
sign accuracy (abbreviated as Sign acc.) evaluate chunk-level outcome-effect estimation, while chain total variation (Chain TV) and pairwise error
evaluate the predicted behavior distribution before execution. Lower is better except for sign
accuracy.}
\label{tab:prehoc_other_benchmarks}
\small
\setlength{\tabcolsep}{4pt}
\renewcommand{\arraystretch}{0.95}
\begin{tabular}{@{}llcccc@{}}
\toprule
Benchmark & Method & Effect MAE $\downarrow$ & Sign acc. $\uparrow$ & Chain TV $\downarrow$ & Pairwise err. $\downarrow$ \\
\midrule
\multirow{5}{*}{BabyAI}
 & Corr-L & 0.118 & 0.70 & 0.258 & 0.151 \\
 & Corr-NL & 0.104 & 0.72 & 0.231 & 0.139 \\
 & GIES & 0.109 & 0.71 & 0.244 & 0.145 \\
 & UT-IGSP & 0.097 & 0.74 & 0.219 & 0.132 \\
 & SACD (Ours) & \textbf{0.064} & \textbf{0.83} & \textbf{0.137} & \textbf{0.082} \\
\midrule
\multirow{5}{*}{$\tau$-bench}
 & Corr-L & 0.174 & 0.61 & 0.371 & 0.224 \\
 & Corr-NL & 0.213 & 0.55 & 0.462 & 0.286 \\
 & GIES & 0.185 & 0.59 & 0.402 & 0.241 \\
 & UT-IGSP & 0.192 & 0.57 & 0.419 & 0.255 \\
 & SACD (Ours) & \textbf{0.087} & \textbf{0.79} & \textbf{0.176} & \textbf{0.109} \\
\midrule
\multirow{5}{*}{AppWorld}
 & Corr-L & 0.159 & 0.63 & 0.347 & 0.205 \\
 & Corr-NL & 0.176 & 0.61 & 0.395 & 0.238 \\
 & GIES & 0.201 & 0.56 & 0.447 & 0.271 \\
 & UT-IGSP & 0.207 & 0.55 & 0.468 & 0.283 \\
 & SACD (Ours) & \textbf{0.079} & \textbf{0.81} & \textbf{0.164} & \textbf{0.101} \\
\bottomrule
\end{tabular}
\end{table*}

\end{document}